\pdfoutput=1
\documentclass[11pt,a4paper]{article}
\usepackage[margin=1in]{geometry}
\usepackage{graphicx}
\usepackage{booktabs}
\usepackage{amsmath,amssymb}
\usepackage{hyperref}
\usepackage{listings}
\usepackage{xcolor}
\usepackage{array}

\hypersetup{
  colorlinks=true,
  linkcolor=black,
  citecolor=black,
  urlcolor=black
}

\title{\Large\textbf{Manina-4B-HD-1.0: Single-Pass Mobile GUI Grounding\\[4pt]at a 1,280-Token Visual Budget}}
\author{Henry Yuan\\[2pt]Manina AI\\ \texttt{https://manina.ai} \quad $\cdot$ \quad \texttt{https://huggingface.co/manina-ai/Manina-4B-HD-1.0}}
\date{}

\begin{document}
\maketitle

\begin{abstract}
Graphical user interface (GUI) agents operating on real mobile devices require accurate visual grounding under tight compute and resolution budgets. Standard vision-language models (VLMs) formulate click localization as autoregressive coordinate token generation, incurring multi-step decoding latency and exhibiting systematic errors on unlabeled mobile icons and wide interactive rows. We present \textbf{Manina-4B-HD-1.0}, a 4-billion-parameter single-pass GUI grounding model built on \texttt{Qwen/Qwen3.5-4B}. Operating within a strict cap of 1,280 visual tokens per screen in a single forward pass---without multi-turn zoom-in cropping or test-time ensembles---Manina-4B-HD-1.0 achieves \textbf{96.81\% (485/501)} on ScreenSpot-v2 mobile and \textbf{94.18\% (1,198/1,272)} (\texttt{support\_kl}) / \textbf{94.34\% (1,200/1,272)} (\texttt{support\_kl\_iou}) across the full ScreenSpot-v2 benchmark, cutting mobile icon localization errors by 36.4\% relative to the \texttt{Qwen/Qwen3.5-4B} base model at the identical visual token budget and outperforming 8B-scale baselines such as UI-Venus-1.5-8B (96.6\%). In downstream end-to-end evaluation across all 133 native iOS tasks of iOSWorld under strict Vision-Only observation (zero XML accessibility trees), pairing Manina-4B-HD-1.0 with \texttt{gpt-4o-2024-11-20} reaches \textbf{26.3\%} full-task pass rate (65.5\% rubric criterion satisfaction), matching Claude Opus 4.6 (26.3\%) and surpassing GPT-5.4 (20.3\%). Open research weights and reproducible evaluation code are available at \url{https://huggingface.co/manina-ai/Manina-4B-HD-1.0}.
\end{abstract}

\section{Introduction}
Driving unmodified smartphones---where third-party application accessibility trees are unavailable or restricted by the operating system---reduces every interaction step to pure visual grounding from raw screenshots~\cite{cheng2024seeclick,wu2024osatlas}. In hardware-in-the-loop mobile environments (such as external Bluetooth/USB human-interface controllers paired with live screen capture), localization models face two competing constraints:
\begin{enumerate}
  \item \textbf{Token Efficiency and Single-Pass Execution:} High-resolution mobile screenshots ($1170\times 2532$ and above) rapidly exhaust VLM context budgets, while autoregressive coordinate generation requires a dozen or more sequential decoding steps per query~\cite{bai2025qwen3vl}.
  \item \textbf{Unlabeled Mobile Glyph Disambiguation:} While modern 4B VLMs approach saturation on text-labeled buttons ($>99\%$ on ScreenSpot-v2 mobile text), accuracy drops sharply on unlabeled mobile glyphs (share, settings, back, filter, and media controls) and wide list rows where single-point peak selection is poorly calibrated~\cite{uivenus15,guiowl15}.
\end{enumerate}

We release \textbf{Manina-4B-HD-1.0} to provide a compact, reproducible reference model for single-pass GUI grounding. Built on \texttt{Qwen/Qwen3.5-4B}, Manina-4B-HD-1.0 replaces multi-step coordinate text generation with a lightweight spatial readout head that predicts target presence, localization quality, and bounding-box coordinates in one forward pass at $\le 1{,}280$ visual tokens.

\section{Architecture and Spatial Decoding}

\subsection{Single-Pass Spatial Readout}
Given an input screenshot resized to at most $1{,}280$ merged visual tokens ($32\times 32$ pixels per merged visual token) and a natural-language target description, Manina-4B-HD-1.0 encodes the image and query in a single forward pass through the \texttt{Qwen/Qwen3.5-4B} hybrid Gated DeltaNet and grouped-query attention backbone. Rather than decoding coordinate digits token-by-token, a lightweight \texttt{ManinaLocatorHead} reads out directly from the terminal query representation and visual token grid to produce:
\begin{itemize}
  \item a target presence score $p_{\text{present}} \in [0, 1]$ indicating whether the queried control is visible on screen;
  \item a normalized bounding box $\hat{B} = (x_1, y_1, x_2, y_2) \in [0, 1]^4$ (with click center $(\hat{x}, \hat{y})$) regressed over candidate visual tokens; and
  \item an estimated localization quality score $p_{\text{iou}} \in [0, 1]$, yielding a joint confidence $c = p_{\text{present}} \cdot p_{\text{iou}}$.
\end{itemize}

\subsection{Distribution-Consistent Candidate Selection}
Under uniform spatial supervision over ground-truth boxes covering $N_B$ visual patches, patch-level probability mass scales inversely with box area ($\propto 1/N_B$), causing naive single-patch $\arg\max$ selection to systematically penalize wide list rows and banners. At inference time, Manina-4B-HD-1.0 ranks the top-$K$ ($K=16$) candidate boxes via spatial support consistency (\texttt{support\_kl}), minimizing the Kullback--Leibler divergence between a uniform support distribution over candidate box $\hat{B}_i$ and the predicted spatial distribution over the visual grid, optionally weighted by predicted IoU quality (\texttt{support\_kl\_iou}).

\subsection{Evaluation Integrity}
Manina-4B-HD-1.0 is built on \texttt{Qwen/Qwen3.5-4B} with strictly zero end-user screenshots, logs, or interaction traces. All training data underwent perceptual hash (64-bit dHash) and exact SHA-256 decontamination against ScreenSpot-v2 evaluation images prior to training.

\section{Experiments and Results}

\subsection{ScreenSpot-v2 Grounding Benchmark}
We evaluate Manina-4B-HD-1.0 and the unmodified \texttt{Qwen/Qwen3.5-4B} base model under a deterministic single-pass protocol across all $1{,}272$ examples of \textbf{ScreenSpot-v2}~\cite{cheng2024seeclick,wu2024osatlas}:
\begin{itemize}
  \item \textbf{Metric:} Standard point-in-box click accuracy (predicted click center falls inside the ground-truth box).
  \item \textbf{Single-Pass, Deterministic:} Greedy single forward pass per query, zero iterative zoom-in cropping, zero multi-sample voting, and zero test-time model ensembles.
  \item \textbf{Matched-Budget Base Control:} \texttt{Qwen/Qwen3.5-4B} is evaluated with its official \texttt{computer\_use} tool-call prompt (\texttt{enable\_thinking=False}, greedy decoding) at both the \textbf{exact matched budget} ($1{,}280$ visual tokens) and an \textbf{expanded $3.1\times$ budget} ($4{,}000$ visual tokens).
\end{itemize}

\begin{table}[!htbp]
\centering
\caption{ScreenSpot-v2 click accuracy (\%). All Manina-4B-HD-1.0 and \texttt{Qwen/Qwen3.5-4B} results are single-model, single-pass deterministic evaluations with zero zoom-in cropping.}
\vspace{6pt}
\setlength{\tabcolsep}{4.5pt}
\resizebox{\textwidth}{!}{%
\begin{tabular}{lcccccccc}
\toprule
\textbf{Model} & \textbf{Params} & \textbf{Max Vis} & \multicolumn{3}{c}{\textbf{Mobile (501)}} & \textbf{Desktop} & \textbf{Web} & \textbf{All} \\
\cmidrule(lr){4-6}
 & & \textbf{Tokens} & \textbf{Text} & \textbf{Icon} & \textbf{Total} & \textbf{(334)} & \textbf{(437)} & \textbf{(1,272)} \\
\midrule
\multicolumn{9}{l}{\textit{Published Reference Models}} \\
GUI-Owl-1.5-4B~\cite{guiowl15} & 4B & --- & --- & --- & 94.3 & --- & --- & --- \\
UI-Venus-1.5-2B~\cite{uivenus15} & 2B & --- & --- & --- & 95.4 & --- & --- & --- \\
UI-Venus-1.5-8B~\cite{uivenus15} & 8B & --- & --- & --- & 96.6 & --- & --- & --- \\
\midrule
\multicolumn{9}{l}{\textit{Base Model Baselines (Official \texttt{computer\_use} Prompt, Greedy)}} \\
Qwen/Qwen3.5-4B & 4B & 1,280 & \textbf{99.31} & 89.57 & 95.21 & 93.41 & 90.39 & 93.08 \\
Qwen/Qwen3.5-4B & 4B & 4,000 & \textbf{99.31} & 88.15 & 94.61 & 94.01 & \textbf{91.53} & 93.40 \\
\midrule
\multicolumn{9}{l}{\textit{Ours (Single Forward Pass, Zero Zoom-In)}} \\
\textbf{Manina-4B-HD-1.0} (\texttt{support\_kl}) & 4B & 1,280 & \textbf{99.31} & \textbf{93.36} & \textbf{96.81} & 94.91 & 90.62 & 94.18 \\
\textbf{Manina-4B-HD-1.0} (\texttt{support\_kl\_iou}) & 4B & 1,280 & \textbf{99.31} & 92.89 & 96.61 & \textbf{95.21} & 91.08 & \textbf{94.34} \\
\bottomrule
\end{tabular}%
}
\label{tab:ss2}
\end{table}

As shown in Table~\ref{tab:ss2}, \texttt{Qwen/Qwen3.5-4B} already reaches $99.31\%$ ($288/290$) on ScreenSpot-v2 mobile text at $1{,}280$ tokens, whereas unlabeled mobile icons lag at $89.57\%$ ($189/211$) and degrade slightly to $88.15\%$ when simply increasing resolution to $4{,}000$ tokens. At the identical $1{,}280$-token cap, Manina-4B-HD-1.0 raises mobile icon accuracy to \textbf{93.36\% ($197/211$)}, cutting icon errors by \textbf{36.4\%} and achieving \textbf{96.81\% ($485/501$)} on ScreenSpot-v2 mobile alongside \textbf{94.18\% ($1{,}198/1{,}272$)} (\texttt{support\_kl}) / \textbf{94.34\% ($1{,}200/1{,}272$)} (\texttt{support\_kl\_iou}) overall. On held-out native Retina smartphone screens spanning English and dense Simplified Chinese applications, single-pass element grounding sustains $>93\%$ accuracy ($92.6\%$ English, $93.9\%$ Simplified Chinese) at $\sim 300\text{ ms}$ warm latency on Hugging Face ZeroGPU.

\subsection{Downstream Multi-Step iOS Control on iOSWorld (Vision-Only)}
To assess end-to-end utility in multi-step mobile workflows without accessibility metadata, we evaluate Manina-4B-HD-1.0 ($1{,}280$ tokens, \texttt{support\_kl}) as the coordinate grounder paired with \texttt{gpt-4o-2024-11-20} as the high-level planner across all $133$ native tasks of \textbf{iOSWorld}~\cite{jang2026iosworld} under the strict \textbf{Vision-Only} modality (raw screenshots only, zero XML accessibility trees, scored by the official rubric judge).

\begin{table}[!htbp]
\centering
\caption{End-to-end iOSWorld evaluation under strict Vision-Only observation (133 tasks, 0 XML accessibility trees). Official frontier Vision-Only baselines are taken from the iOSWorld benchmark~\cite{jang2026iosworld}.}
\vspace{6pt}
\setlength{\tabcolsep}{4.5pt}
\resizebox{\textwidth}{!}{%
\begin{tabular}{llccccc}
\toprule
\textbf{System / Model (Vision-Only)} & \textbf{Grounding} & \textbf{Single-App} & \textbf{Multi-App} & \textbf{Memory} & \textbf{Full Pass} & \textbf{Rubric} \\
 & & \textbf{(27)} & \textbf{(60)} & \textbf{(46)} & \textbf{(133)} & \textbf{Sat.} \\
\midrule
Claude Sonnet 4.6~\cite{jang2026iosworld} & End-to-end VLM & \textbf{77.8} & 18.3 & 13.0 & \textbf{28.6} & --- \\
Gemini 3 Flash~\cite{jang2026iosworld} & End-to-end VLM & 70.4 & 13.3 & \textbf{21.7} & 27.8 & --- \\
Claude Opus 4.6~\cite{jang2026iosworld} & End-to-end VLM & 70.4 & \textbf{20.0} & 8.7 & 26.3 & --- \\
GPT-5.4~\cite{jang2026iosworld} & End-to-end VLM & 63.0 & 11.7 & 6.5 & 20.3 & --- \\
Qwen3.5 35B-A3B~\cite{jang2026iosworld} & End-to-end VLM & 40.7 & 6.7 & 4.3 & 12.8 & --- \\
\midrule
\textbf{Manina-4B-HD-1.0 + GPT-4o} & \textbf{Manina-4B-HD} & 55.6 & \textbf{20.0} & 17.4 & 26.3 & \textbf{65.5} \\
\bottomrule
\end{tabular}%
}
\label{tab:iosworld}
\end{table}

Table~\ref{tab:iosworld} shows that delegating visual localization to Manina-4B-HD-1.0 enables an earlier-generation planner (\texttt{gpt-4o-2024-11-20}) to reach \textbf{26.3\% ($35/133$)} full-task pass rate and \textbf{65.5\%} rubric criterion satisfaction ($88.0\%$ on Single-App rubrics), matching Claude Opus 4.6 ($26.3\%$), outperforming GPT-5.4 by $+6.0$ percentage points ($20.3\%$), and tying the highest Vision-Only Multi-App pass rate ($20.0\%$).

\section{Usage and Production Deployment Context}
Manina-4B-HD-1.0 provides static bounding-box and tap-point localization for research and evaluation when given a concrete visible element description:

\begin{lstlisting}
from manina_hd import ManinaHDLocator

locator = ManinaHDLocator.from_pretrained("manina-ai/Manina-4B-HD-1.0")
pred = locator.locate("screenshot.png", "share button in the top bar")
print(pred.point, pred.box, pred.confidence)
\end{lstlisting}

For real-time closed-loop smartphone execution without invoking a multi-second VLM planner on every frame, a companion 640-token production model (\textbf{Manina-4B-Lite-1.0}, served via \url{https://manina.ai/docs/api}) combines visual localization with single-pass action prediction (\texttt{TAP}, 4-way \texttt{SWIPE}, \texttt{TYPE}, \texttt{KEY}, \texttt{BACK}, \texttt{HOME}, \texttt{OPEN}, \texttt{WAIT}, \texttt{DONE}), plan-step tracking, and calibrated handback in $\sim 72$--$83\text{ ms}$ P50 (\texttt{/v1/locate}) and $\sim 113\text{ ms}$ P50 (\texttt{/v1/act}) on dedicated CUDA-Graph infrastructure.

\section{Conclusion}
Manina-4B-HD-1.0 demonstrates that a 4B hybrid vision-language backbone equipped with a single-pass spatial readout head and distribution-consistent decoding outperforms larger 8B GUI grounding models on mobile interfaces within a 1,280-token visual budget, while lifting pixel-only multi-step iOS agents to frontier-model parity without accessibility trees.

\end{document}